# Discovering Hidden Nanoscale Features with Agent-Reviewed Active Learning Across Heterogeneous Parameter Spaces in Autonomous Microscopy

Jiawei Gong,[1,2] Mallory Pierce,[1,2] Luke Schneider,[1,2] Rama Vasudevan,[1] Yongtao Liu[1*]

[1] *Center for Nanophase Materials Sciences, Oak Ridge National Laboratory, Oak Ridge, TN 37830, USA*

[2] *Mechanical Engineering, The Pennsylvania State University Behrend, Erie, PA 16563, USA*

*liuy3@ornl.gov

## Abstract

Autonomous experiments driven by active learning usually work within a parameter space and a model that are both fixed before the experiment begins, which limits discovery when important factors lie outside that space. In particular, it is often difficult to incorporate different parameters into a single space or to fuse heterogeneous parameter spaces. To address this limitation, we develop a multimodal learning framework that incorporates multiple heterogeneous parameter spaces into one active-learning loop, in which an LLM reviewer, with optional human input, identifies which parameter space is most informative and changes the model in use accordingly. In an autonomous conductive atomic force microscopy experiment, we integrate structure-based deep kernel learning with coordinate-based Gaussian process regression in the presence of a controlled hidden feature that alters the spectroscopic response without appearing in the structural image. The two models have complementary strengths: structure-based learning captures variations that correlate with surface structure, whereas coordinate-based learning is better at identifying the spatially localized hidden feature, which is unrelated to surface structure. Our results indicate that LLM-reviewed active learning combines these strengths in real time, it samples the hidden feature as well as the structure-relevant regions. The LLM reviewer switches between models as evidence accumulates, shifting toward the model that can discover more, and it records a hypothesis with every decision, so its reasoning can be inspected after the experiment, which is important for mechanistic understanding in self-driving laboratories. Notably, the reviewer judges how to combine the models from real-time observations and uses a model only when it helps the experiment. By hosting multiple models over different parameter spaces, with an LLM reviewer and human experts steering the strategy, this framework offers a general route to autonomous experiments that are not limited by the parameter space and model chosen at the outset.

# Introduction

Autonomous science is revolutionizing how scientific research is conducted by transforming experimental discovery from a manual, intuition-guided practice into an autonomous, closed-loop process [1–8]. In particular, self-driving laboratories (SDLs) integrating automated synthesis, characterization, data analysis, and decision-making into a closed-loop have dramatically increased experimental throughput and promise to shorten the materials optimization and discovery cycle [9–14].

At the core of every SDL is a machine-learning (ML) framework, usually Bayesian Optimization (BO), that predicts outcomes and selects the next experiment. These predictions are made over a predefined search space consisting of a set of controllable or measurable variables the researchers presume to be relevant. As a result, once the loop is created with a particular search space, the discoveries it can make are bounded by the choice of the search space. Any factors lying outside the search space remain invisible to the loop no matter how many experiments are performed. The ML model can only associate experimental outcomes with the variables explicitly represented in its input space, and any mechanistic understanding derived from the loop is therefore constructed within this predefined set of variables.

One way to relax the fixed search space is to treat its initial bounds as a starting guess instead of a fixed commitment [15–17]. The predefined space serves as the starting point, and the optimizer enlarges it as the campaign proceeds, so that less depends on expert judgment at the outset. Another strategy targets the design problem instead of the bounds. In addition, our earlier work of hypothesis learning adds a choice between competing physical models, with a policy rewarding a model when its predictive uncertainty falls [18, 19]. The competition plays out over the same predefined inputs, such as the composition of a combinatorial library or the pulse conditions of a domain-switching experiment, and the algorithm decides where to measure next in the search space.

In these methods the researcher still chooses the variables of the search space. The algorithms change the bounds of the space or the physical model fitted to it, and none introduces a new variable, process step or measurement modality. Factors outside the parameter space may still causally influence the experimental outcome, but their effects cannot be directly identified or incorporated into the inferred mechanism [20, 21]. For example, SDLs for materials synthesis experiment have efficiently navigated the search space spanning composition, temperature, and solvent selection. Even in such well-designed experiments, an unaccounted factor, such as ambient humidity, could also critically influence the synthesis outcome [22–27]. Because humidity is not represented in the search space, the SDL would attribute variations in the outcome to the variables included in the defined search space without recognizing humidity as an underlying causal factor.

In the above example, humidity, if it is known, can be a controllable factor and included in the same parameter space consisting of composition, temperature, and solvent. However, in some cases, relevant factors may not be naturally incorporated within the same parameter space, and multiple different factors could each be responsible for the experiment outcome. In addition, the relationships between different factors and experiment outcomes are not mutually exclusive.

Because the physical mechanisms that give rise to an observed phenomenon can co-exist, multiple parameter–property correlations may hold simultaneously. For instance, in thin-film functional materials, local performance can be governed by surface morphology, bulk defects, buried interfaces, and underlying layers. These factors are physically distinct and are characterized by different modalities; they cannot be collapsed into a single unified parameter space and must therefore be represented separately. The factor controlling performance in one region may differ from the one controlling it elsewhere. One potential solution is multimodal learning framework. By incorporating information across multiple modalities, multimodal models can account for a broader range of potentially relevant factors that would otherwise remain outside a conventional autonomous science loop. Thus, expanding the discovery space of an SDL requires developing multimodal learning framework that connect heterogeneous sources of information to experimental outcomes.

Additionally, although multiple different factors could each be responsible for the observed behavior, it is usually unclear at the outset which one is at play. For instance, in heterogeneous functional thin films, different mechanisms may dominate at different locations of the same film due to spatial variation in structure and composition. Therefore, deciding or identifying which parameter space to interrogate is therefore as important as optimizing within any single one. To enable genuine mechanistic discovery, an SDL should not only iteratively learn the relationship between predefined parameters and results, but also actively determine which parameter space is most strongly correlated with the target property. In this sense, mechanistic discovery is not a pure optimization problem but a joint problem of hypothesis discrimination (i.e., selecting among competing candidate mechanisms) and relationship learning within the selected mechanism [18, 19]. These considerations reframe the objective of autonomous mechanistic discovery. An SDL aimed at genuine mechanistic discovery must go beyond iteratively learning the relationship between a fixed set of parameters and a measured result: it must also identify which parameter space among several co-existing candidates dominates, and under what conditions it does so.

In this work, we develop large language model reviewed active learning (LRAL), which identifies the set of parameters that are most predictive of a target property and hence reveals the factors driving that property. LRAL combines multimodal surrogate models, each predicting the target property from a different set of parameters, with an LLM agent that monitors them and learns which parameter space matters most for a given material behavior under varying experimental conditions. We implemented the LRAL for autonomous microscopy, where the dominant factor can shift with experimental regime. For example, in some cases nanoscale structure primarily determines the local response, whereas in others spatial coordinates or hidden environmental variables play a larger role. The dominant factor can also vary within a single experiment, with one parameter space governing behavior in one sub-region and a different one governing it elsewhere. By disentangling these competing contributions and identifying the conditions under which each parameter space dominates, LRAL provides mechanistic insight into material properties; this insight is further considered to adjust the experiment in real time. LRAL represents a step towards mechanistic discovery in autonomous experimentation of nanoscience.

# Results and Discussion

The limitation that a fixed input parameter space bounds what an SDL can discover can be illustrated through a concrete example. For example, an autonomous experiment of thin film deposition defines its input parameter space by the film’s composition, e.g., the stoichiometry or ratio of phases, and take electrical conductivity as its target optimization property. The SDL repeatedly selects a composition, synthesizes the corresponding film, measures its conductivity, and uses Bayesian optimization (BO) to choose the next composition, aiming to improve the conductivity [28]. In this setup, an assumption is that the property is governed by composition; in reality, the conductivity of a thin film can also be affected by other factors, e.g., microstructures such as grain size and crystallographic texture. The SDL is set up to only explore composition but never see microstructures. Because the SDL only varies composition, it is confined to the parameter space of composition and cannot recognize when the property is instead set by the microstructure. For example, if the conductivity is in fact controlled by grain-boundary density, two films of the same composition may perform very differently, and the SDL cannot attribute this difference to grain-boundary density; it can only read it as unexplained scatter in the composition–property relationship. Notably, composition and microstructure are two distinct parameter spaces, which cannot be collapsed into one.

In this case, an autonomous experiment is confined to the parameter space defined at the outset. When the property is governed by a factor outside this definition, the loop has no way to represent it, and measurements with identical inputs that nonetheless differ appear as unexplained scatter. The ML then misreads the parameter-result relationship, which is exactly the failure that a mechanistic discovery must avoid. This distortion arises from blind spots in the experiment’s own definition, since the parameter space most predictive of the property was never among those that the ML could see. The limitation cannot be resolved from within the original loop, instead a multimodal learning framework can be adopted to weigh several candidate parameter spaces and identify which one is at play.

The same limitation appears in autonomous microscopy [29–36]. Deep kernel learning (DKL) [37] has been the choice to drive local spectroscopy characterization in microscopy by learning the relationship between local nanoscale structural features characterized in imaging mode and the corresponding local spectroscopic response [38–40]. DKL contains a neural network that compresses the nanoscale structure at each location into a compact latent space, and a Gaussian process regression (GPR) that maps this latent space to the local spectroscopic response while making prediction and uncertainty at every unmeasured location, the acquisition function uses this mapping to choose the most informative location to measure next, and each new spectrum is folded back in to refine the structure-spectroscopy relationship on the fly. This rests on an assumption that the local spectroscopic response is determined by nanoscale structure acquired by fast image scans, which is often reasonable but not always correct. Hidden factors, such as subsurface defects and buried interface, can alter the spectroscopic response without appearing in fast image scans, for instance through proximity to bulk property and/or a buried defect rather than by the nanoscale structure visible in image scan, as shown in Figure 1. In these cases, the response may depend not only on structural features but also on the spatial coordinates, and it may even be controlled largely by spatial coordinates that locate these subsurface features.

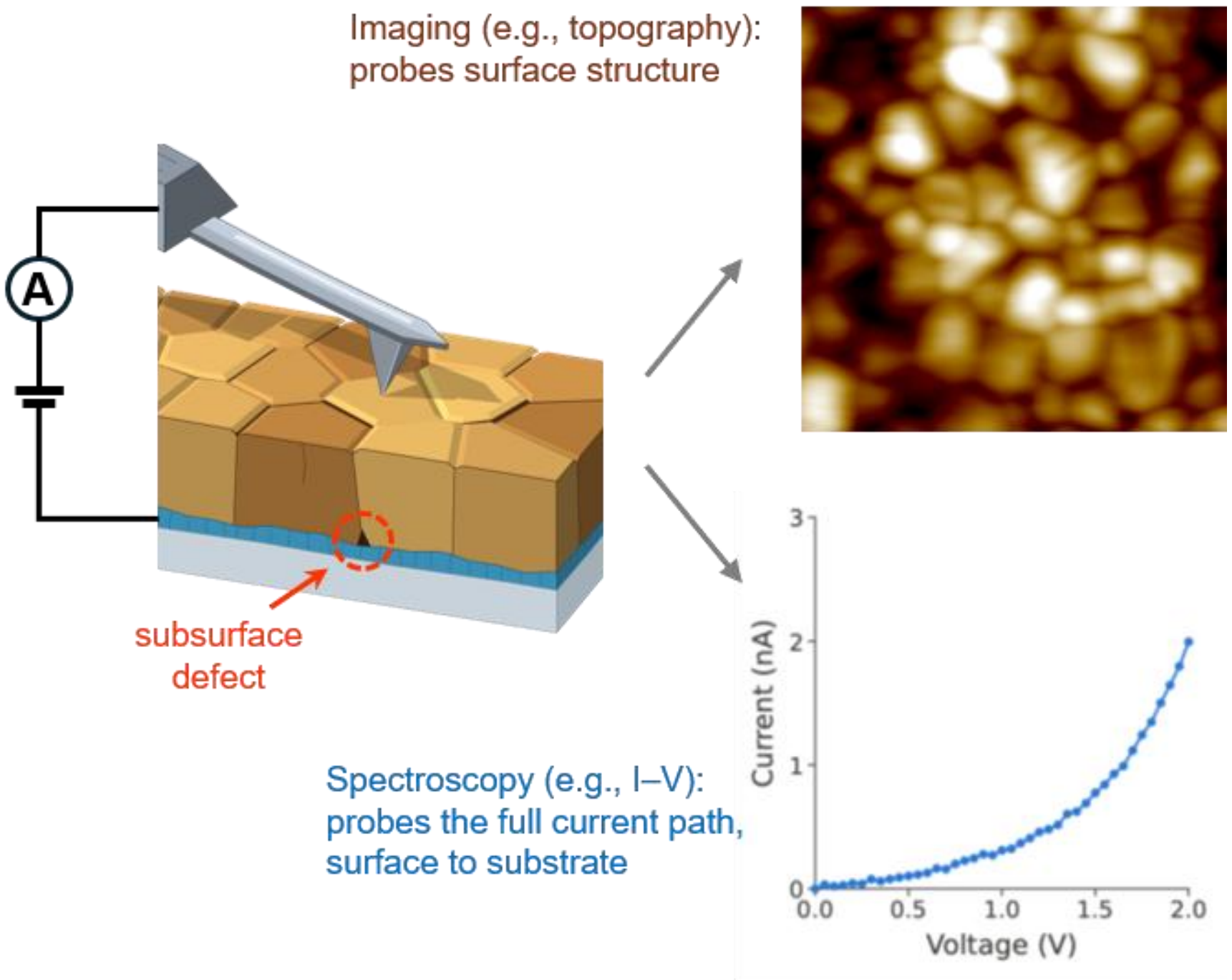

Figure 1. In microscopy characterization, imaging and spectroscopy probe different parts of the sample. Schematic of a scanning probe measurement on a polycrystalline thin film. Imaging (e.g., topography) captures only the surface structure, whereas spectroscopy (e.g., an I–V curve) probes the full current path from surface to substrate. A subsurface defect (red circle) is therefore invisible in the image yet can still shape the measured I–V response.

To investigate this problem, we employ a model dataset with a known ground truth, comparing structure-driven and coordinate-driven exploration [41, 42]. The dataset is a conductive atomic force microscopy (cAFM) current-voltage (IV) hyperspectral measurement of a $BiFeO_3$ (BFO) thin film, as detailed in our earlier publication [43]. In BFO, the ferroelectric domains are insulating while the domain walls are conductive, so the local conductivity varies with the nanoscale domain structure (Figure 2a), making it a natural test case for a structure-driven strategy where the conductive response can be predicted from local structural features. However, cAFM measurements probe the full current path from surface to substrate [44–47], so the surface domain structure is not the only factor that determines the local conductivity, subsurface (i.e., hidden) features may also affect the conductivity. Therefore, the IV behavior is determined not only by the domain structure but also by subsurface features that are invisible in the imaging measurements.

To probe how a hidden subsurface feature outside the structural parameter space affects the structure-driven active-learning process, we superimpose an artificial, fully known feature that leads to a local increase in conductivity. This feature is designed to be invisible in the structural image (Figure 2a), mimicking a subsurface defect (this hidden feature will be referred as defect hereinafter) that leaves no signature in a surface image scan. Therefore, its effect lies outside the structural parameter space and no structural features from the image scan can account for the conductivity it induces. Instead, the hidden feature is defined by its spatial location, and its influence can be captured by the coordinate parameter space. Because the ground truth contribution of the hidden feature is known, we can measure how well the structure-driven exploration and coordinate-driven exploration strategies recover it. The spectroscopic response at each pixel is represented by a scalar descriptor, i.e., turn-on voltage $V_{on}$ (Figure 2b), the bias at which the current first crosses a reference level. Figure 2c shows the spatial distribution of $V_{on}$ without the effect from the hidden features, whereas Figure 2d shows the spatial distribution of $V_{on}$ affected by the hidden features, where a lower $V_{on}$ is observed around the artificial defect.

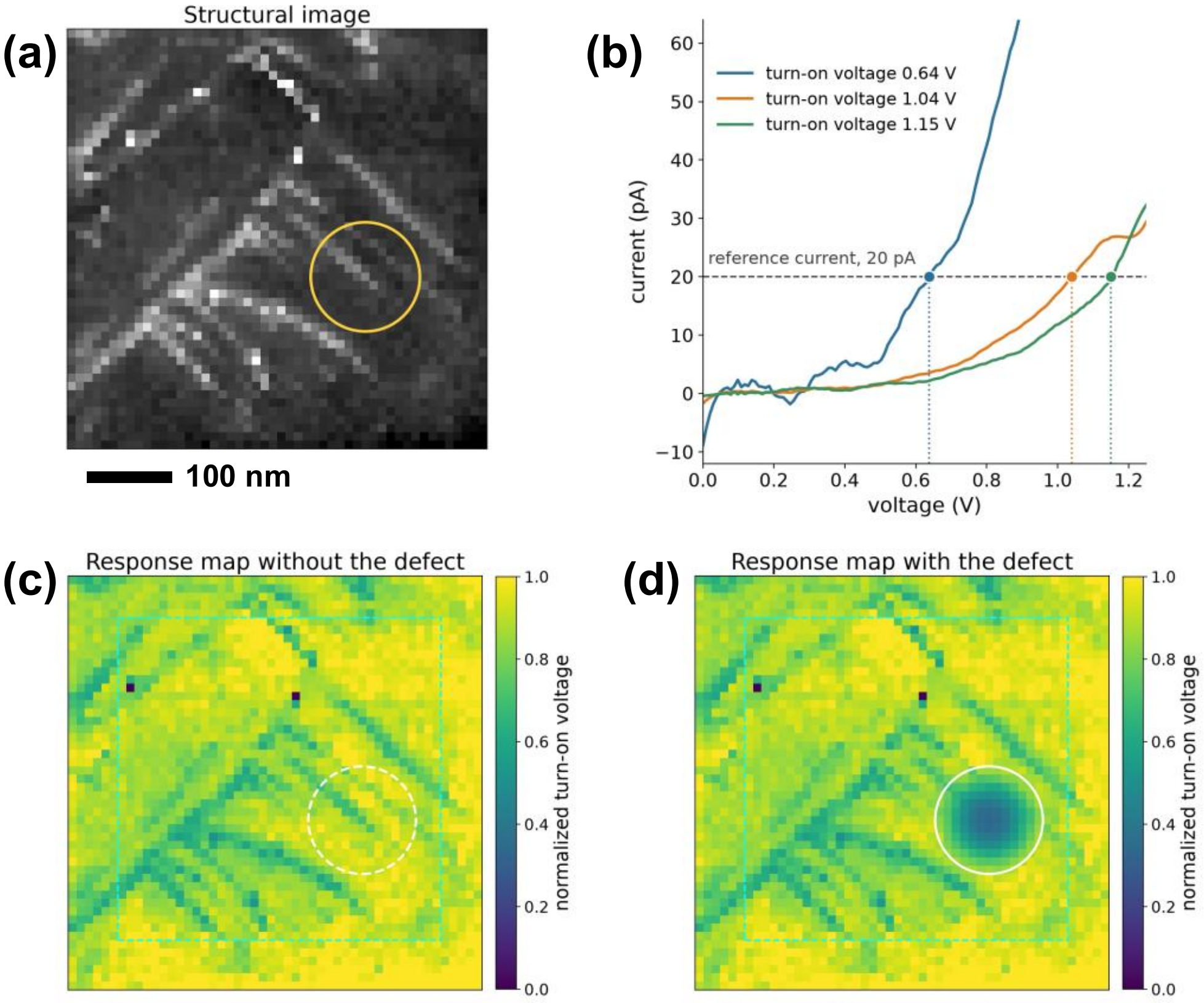

Figure 2. The model dataset and injected hidden feature. (a) Structural image as the only input to the structure-driven model. The yellow circle marks the region of the injected feature. (b) Representative I-V curves illustrating the extraction of turn-on voltage, defined as the voltage at which the current reaches the reference current. Normalized turn-on voltage $V_{on}$ (c) without and (d) with the defect effect.

### *Multimodal Learning over Multiple Parameter Spaces*

We first compare prediction accuracy under the two parameter spaces, structure and coordinate. Because an ML model is trained to map a specific parameter space onto the target property, the parameter space and the ML task are tightly coupled, so switching from one parameter space to another generally requires reformulating the model itself. In our setup, we therefore use two different models. DKL maps the relationship between nanoscale structure and the spectroscopic response, and GPR maps the relationship between spatial coordinates and the spectroscopic response. In this setting, DKL takes image patches as inputs and GPR takes coordinates as inputs. Since the image patches are high-dimensional as each image patch contains many pixels; in DKL, a neural network therefore first compresses the high-dimensional structure in each patch into a compact latent space, and a GP then maps this latent space to the spectroscopic response, providing both a prediction and an uncertainty estimate at every location. Spatial coordinates (x, y) are already low-dimensional, so they are directly fed into a GPR for training and prediction.

Figure 3 compares DKL and GPR predictions averaged over 20 runs with both models trained on the 200 randomly selected data points. The domain pattern is well captured by the DKL prediction (Figure 3a). DKL successfully reproduces the domain-structure-associated variation in the spectroscopic response; however, at the hidden defect, the residual increases substantially relative to the surrounding regions (Figure 3b). Notably, within the hidden feature region, DKL prediction (Figure 3a) remains strongly correlated with the domain structures, even though the true spectroscopic response is no longer governed by the domain structure in this region. The high residual (Figure 3b) and the incorrect correlation with the domain structure (Figure 3a) indicate that DKL fails to capture the true mechanistic relationship governing the response in the hidden-feature region.

In contrast, the GPR prediction (Figure 3c) with coordinates as inputs captures the hidden defect more effectively but does not reproduce the structure-driven contrast as well as DKL. In addition, the residual map (Figure 3d) shows a substantially lower residual at the hidden feature. These complementary behaviors indicate that GPR with coordinates as inputs is more sensitive to the localized hidden feature, whereas DKL with image patches as inputs more effectively captures variations correlated with the nanoscale structures.

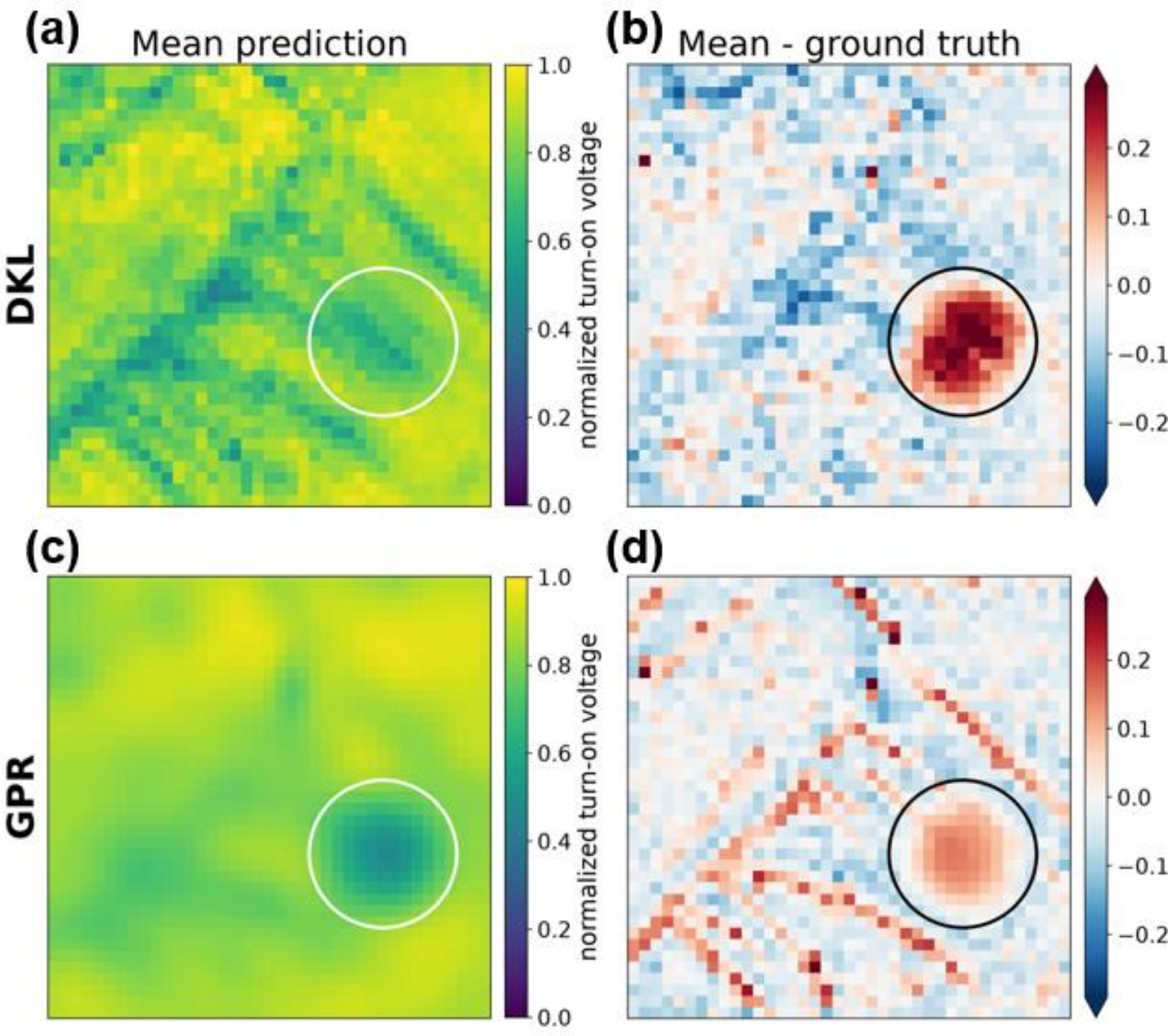

Figure 3. Predictions from two parameter spaces trained on the same 200 random samplings averaged over 20 random seeds. (a), (c) predictions from DKL and GPR, respectively; where the input parameter of DKL is image patch and input parameter of GPR is coordinate. (b), (d) mean residual of DKL and GPR predictions, calculated by mean predictions minus ground truth. Both mean prediction maps and residue

maps indicate that DKL can construct fine structures better, but GPR can construct defect-related behavior better.

We also examined how structure-based DKL and coordinate-based GPR guide active sampling under fixed uncertainty weights ($\beta = 0.1$, 1, 5, and 15) using a lower confidence bound acquisition function. For each setting, 20 runs were conducted, each starting from 20 random initial measurements followed by 100 model-selected acquisition steps. Figure 4 shows the sampling density over 20 runs. At all $\beta$ values, DKL rarely samples measurement in the hidden defect regions in acquisition steps. In contrast, GPR samples heavily around the hidden defect regions. For comparison, we also performed both experiments on the dataset without the injected defect. As shown in Figure S1, the DKL sampling density is similar to that with defect, while the GPR sampling density does not show sampling cluster around the region where the defect had been injected. The difference between the GPR results with and without the defect indicates that GPR can identify location-dependent behavior, whereas DKL is sensitive to information present in the structural data. These results distinguish the ability of structure-driven DKL and coordinate-driven GPR to locate a hidden feature.

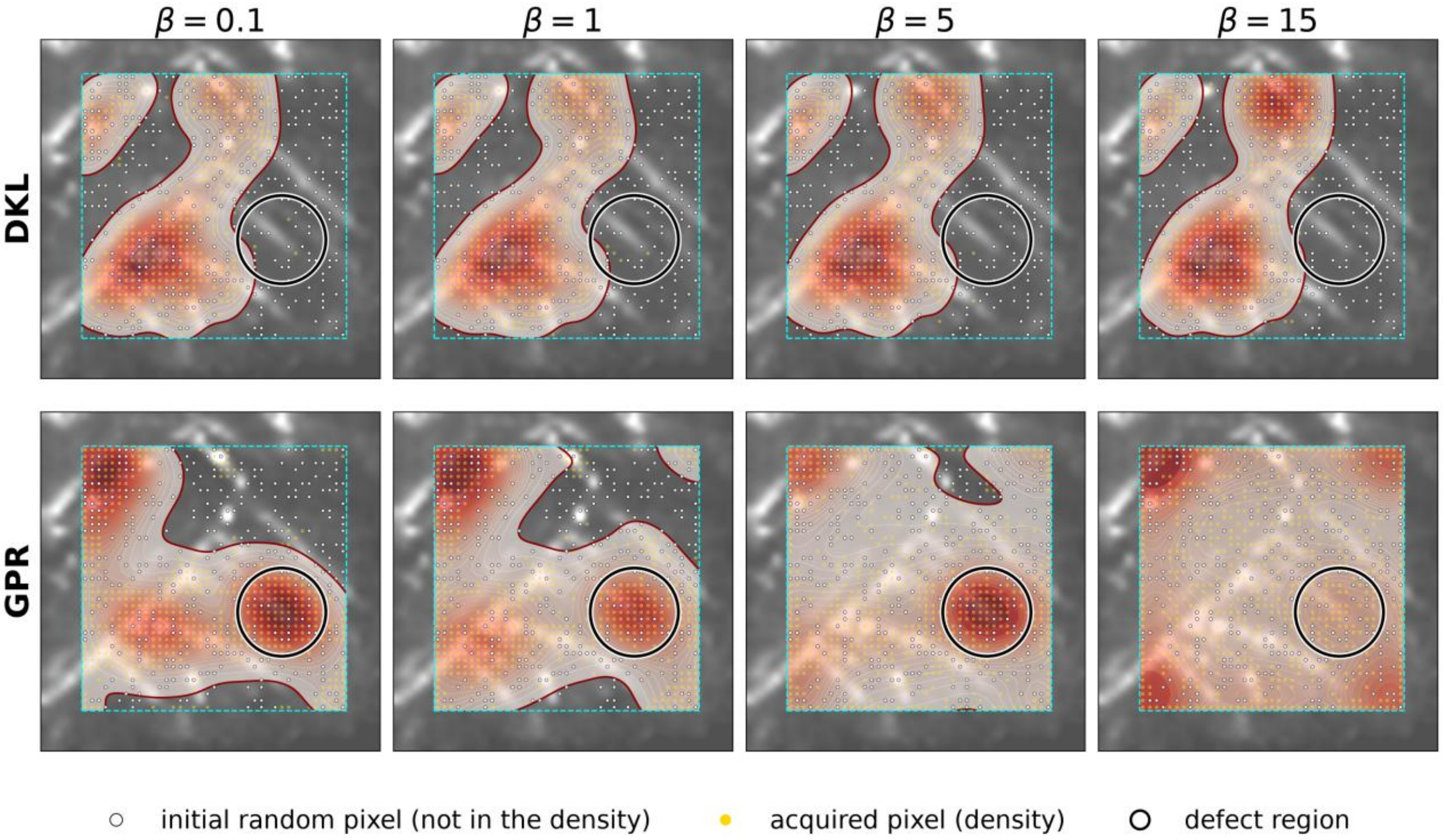

Figure 4. Sampling density map of structure-based DKL and coordinate-based GPR on the dataset with injected hidden defect, for acquisition $\beta$ values of 0.1, 1, 5, and 15.

These studies indicate that the structure-driven and coordinate-driven strategies have complementary strengths, each performs better at discovering the phenomena that are strongly correlated to its own parameter space. This complementarity implies that no single parameter space can represent the full range of behavior in a material, and that comprehensive autonomous discovery requires reasoning across multiple representations of the same system. However, such a combination is not straightforward, different representations or parameter spaces (e.g., structures vs. coordinates in this study) cannot be directly merged into a single space, and each is served by its own ML model.

Addressing this limitation requires a different paradigm. Rather than merging multiple parameter spaces, we can run multiple models in parallel, with a decision made at each step about which model’s prediction to act on. This fundamentally changes the problem from simple data and decision fusion into real-time reasoning and selection, a capability essential for autonomous experiments to explore beyond the bias of any single model. In this experiment, for example, with two channels running DKL and GPR to make predictions in real time, where the DKL model takes image patches as input and the GPR model takes coordinates as input. The central question becomes which channel should drive the next measurement. When the ground truth is unknown in a real experiment, this decision cannot be made by comparing with a reference. It must instead be a reasoning process that weighs the behavior of each channel against the evidence gathered so far. This calls for human expert or a reasoning agent that evaluates the two models in real time experiments.

### ***An agent-driven multimodal framework***

We therefore build an LLM-reviewed active learning (LRAL) that couples multiple channels, in this work the DKL and GPR channels described above, with an LLM reviewer (Figure 5). A single pool of measured responses feeds both channels, the DKL channel pairs each response with the structural-image patch around the measured pixel, while the GPR channel pairs it with the pixel coordinates alone. Both models are refit after every measurement and both predict the response and its uncertainty at every unmeasured location; however, only one model as the driver chooses the next location to perform spectroscopy measurement.

Notably, the LLM reviewer does not choose measurement location itself. Instead, it monitors both channels through the evidence each new measurement provides and decides which model drives the next block of five to ten measurements and how long that block is. The LLM reviewer is consulted again only when the block ends. Before each decision, the LLM reviewer receives a structured summary of the experiment so far, as shown in Figure 5, including the state of the run and the remaining budget, the prediction errors of both models on the pixels measured to date, a coarse regional summary of where measurements were taken and how the two models’ predictions differ, the unmeasured pixels where the models disagree most, and the pixels each model would measure next. With every decision, the LLM reviewer records a short hypothesis explaining its choice and an expectation of what the block should find. The LLM reviewer may also raise questions that requires human experts to answer, the human answers will be added to evidence packet (this will be discussed later as well). These entries, along with what was actually measured, are returned to the LLM reviewer at later decisions, so that it can check its earlier reasoning against the outcome and revise it. In all our experiment, DKL drives the first block by default.

The planner can also take guidance from a human expert. As shown in Figure 5, three forms of human input are supported, including standing guidance given before the run and shown at every decision, notes added while the run is in progress, and answers to questions the LLM reviewer itself raises. Input that arrives during the run is collected at the next block boundary, and the LLM reviewer may pose one question per decision, where the answer from human expert would inform its decision or change its choice; an unanswered question is simply reported back to it as unanswered. The LLM reviewer is instructed to treat human input as advice, i.e., follow it unless the measured evidence clearly contradicts it, and to state in its hypothesis whether it followed the advice and, if not, why. A run with no human input proceeds exactly as a fully autonomous one. This design lets domain knowledge be incorporated into the experiment, while the choice of individual measurements is still done by the surrogate models.

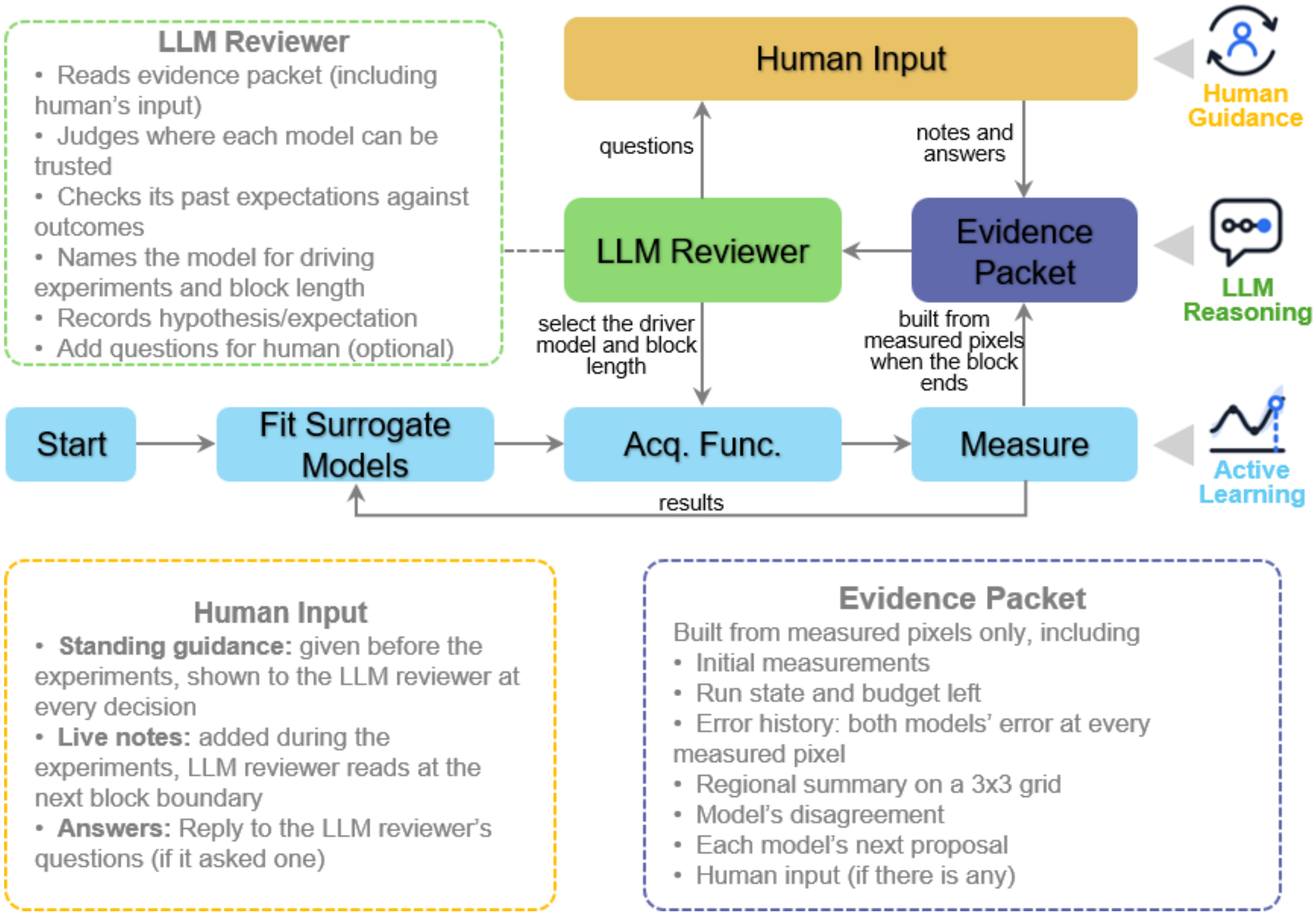

Figure 5. Workflow of the LLM-reviewed active-learning framework. The active-learning loop (blue) fits the DKL and GPR surrogate models, applies the acquisition function, and measures the selected pixel, with each result fed back to refit the models. When a block of measurements ends, an evidence packet (purple) is built from the measured locations and passed to the LLM reviewer (green), which selects the driver model and the length of the next block, and records a hypothesis and expectation for it. Human input (orange) is optional. The dashed boxes list the reviewer’s tasks, the forms of human input, and the contents of the evidence packet.

Figure 6a shows the sampling density over 20 runs. LRAL samples around the hidden-defect regions, and it also samples the structure-relevant locations that DKL favors. To see how it does both, we looked at which model LRAL selected over the course of each run (Figures 6b and 6c). LRAL never sets on a single model, every run alternates between DKL and GPR, with about six switches per run. DKL often dominates the early part of the experiment, and the balance then shifts toward GPR, whose share of steps rises in the second half (Figure 6c). As a control, we also ran LRAL on the same data without the injected defect, these results are shown in Supplementary Information Figure S2. As expected, the sampling density map (Figure S2a) shows fewer measurements around the location where the defect was injected in the other dataset. LRAL also relies on DKL much more strongly here (Figure S2b and S2c), because DKL has been the model of choice for such tasks. GPR’s turns are also very short, most just last a single block, after which LRAL returns to DKL. This is what we expected—without the defect there is no low-response region for GPR to find, so LRAL does not stay with GPR. Taken together, the experiments on the hidden-defect (Figure 6) and defect-free (Figure S2) datasets show that LRAL responds to what is measured in real time rather than follows a fixed schedule.

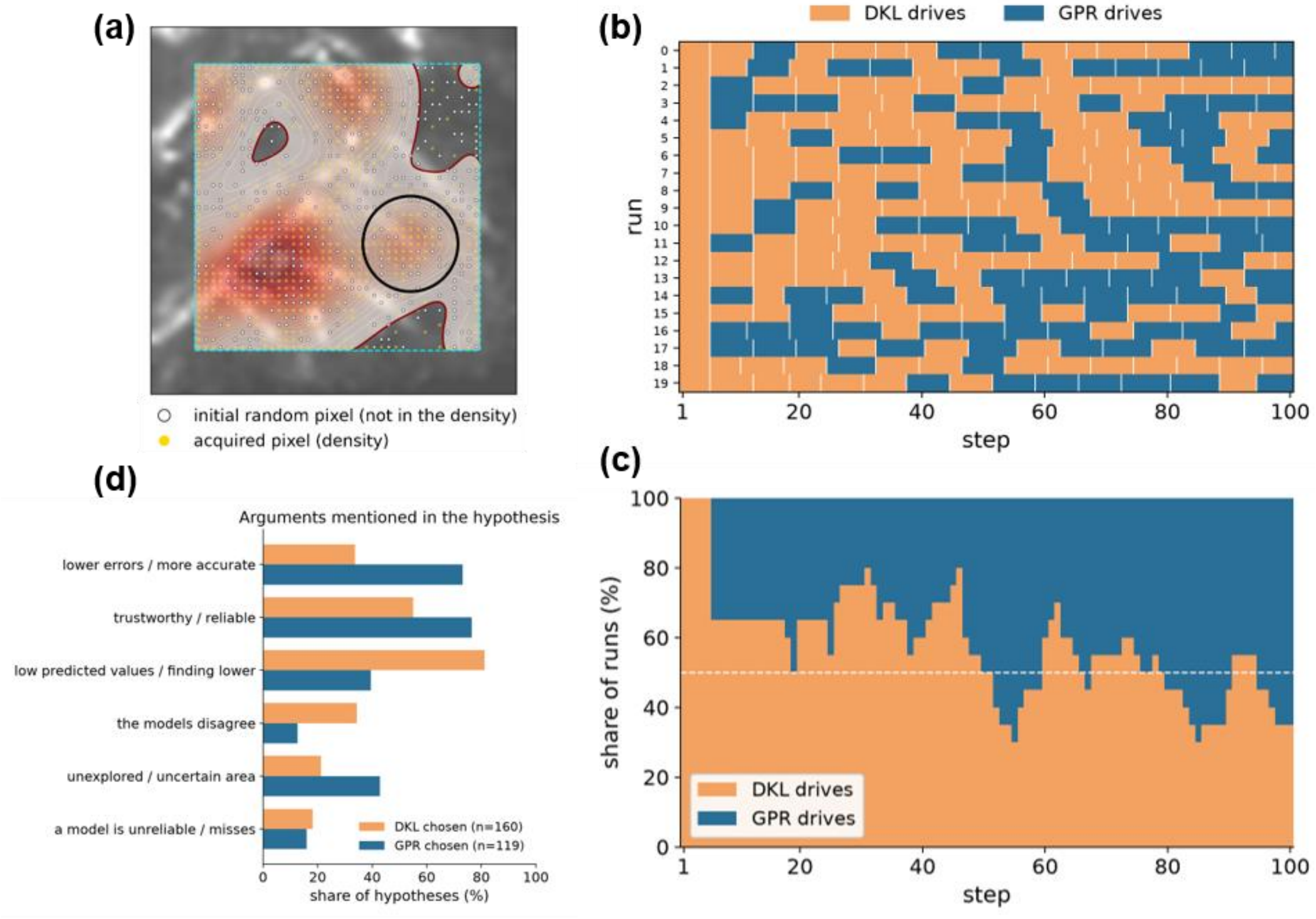

Figure 6. Behavior of the LLM reviewer over 20 runs on the hidden defect dataset (a) Sampling density of the acquired pixels overlaid on the structural image; the black circle marks the injected hidden defect, and the initial random pixels are shown separately and not counted in the density. (b) Driver model selected by the reviewer at each step of each run. (c) Share of runs driven by each model at each step. (d) Arguments mentioned in the LLM reviewer’s hypotheses, shown as the share of hypotheses containing each argument, for decisions in which DKL or GPR was chosen.

To see how LRAL justifies its choices, we also classified the hypothesis written at each decision by the kinds of argument it mentions. LRAL justifies the two models differently (Figure 6d). When it chooses GPR, it argues mainly from the record—most of these hypotheses cite GPR’s lower prediction errors and describe it as trustworthy or reliable. When it chooses DKL, it argues mainly from promise—most of these hypotheses point to DKL’s low predicted values and the prospect of finding a lower response. In addition, disagreement between the two models is used more often as a reason to follow DKL, whereas unexplored or uncertain areas are used more often as a reason to follow GPR, and such uncertain areas are exactly what the hidden defect introduces.

## Conclusions

In summary, we developed LLM-reviewed active learning, a multimodal framework that lets a self-driving experiment determine, as it proceeds, which parameter space should guide measurement. Using autonomous microscopy as a model system, we showed that structure-based DKL and coordinate-based GPR capture complementary aspects of the same spectroscopic response: DKL learns variations associated with visible nanoscale structure, whereas GPR better identifies a localized feature absent from the structural image. The LLM reviewer evaluates the evidence accumulated during the experiment and switches between the two models, with optional input from a human experimenter. The resulting strategy sampled the hidden feature as well as the structure-relevant regions, which shows that selecting the parameter space can itself be part of the autonomous loop and need not be an assumption fixed before the experiment.

Future SDLs will need to move from “optimize over a static hyper-rectangle” toward learning both what to optimize and which parameter spaces matter. Our framework provides a path toward this by allowing competing sources of information, such as structure, spatial location, composition, processing conditions, spectroscopy, and environmental variables, to be evaluated as an experiment unfolds. Such adaptive selection could be particularly valuable for heterogeneous materials, multimodal characterization, and the discovery of buried or otherwise hidden phenomena that the initially chosen measurements do not represent. Future work can extend the framework to additional parameter spaces and experimental modalities, improve the transition from broad exploration to detailed characterization once a new feature is found, and ultimately integrate the approach with instrument-in-the-loop experimentation. Because the framework can host multiple models over different parameter spaces, with an LLM reviewer and a human experimenter steering the strategy while the models choose each measurement, it frees autonomous experiments from the parameter space and model chosen at the outset, so that factors outside the initial definition can still be found. This offers a general route past the hidden-variable bottleneck toward more adaptive experimentation and deeper mechanistic discovery.

## Data Availability

Data and code for this work are available in the manuscript, Supporting Information, or at Github: https://github.com/yongtaoliu/LRAL

## Author Contributions

Y.L. conceived the research. Y.L. designed the LLM-reviewed active learning. J.G., M.P., and L.S. performed analysis. R.V. acquired the cAFM dataset. Y.L. and J.G. wrote the manuscript with support from all the coauthors.

## Acknowledgements

This work (LRAL development and cAFM dataset) was supported by the Center for Nanophase Materials Sciences (CNMS), which is a US Department of Energy, Office of Science User Facility at Oak Ridge National Laboratory. This work was supported in part by the U.S. Department of Energy, Office of Science, Office of Workforce Development for Teachers and Scientists (WDTS) under the Visiting Faculty Program (VFP). This work was supported in part by the U.S. Department of Energy, Office of Science, Office of Workforce Development for Teachers and Scientists (WDTS) under the Science Undergraduate Laboratory Internships (SULI) Program.

# Supplementary Information for

# Discovering Hidden Nanoscale Features with Agent-Reviewed Active Learning Across Heterogeneous Parameter Spaces in Autonomous Microscopy

Jiawei Gong,[1,2] Mallory Pierce,[1,2] Luke Schneider,[1,2] Rama Vasudevan,[1] Yongtao Liu[1*]

[1] *Center for Nanophase Materials Sciences, Oak Ridge National Laboratory, Oak Ridge, TN 37830, USA*

[2] *Mechanical Engineering, The Pennsylvania State University Behrend, Erie, PA 16563, USA*

*liuy3@ornl.gov

# Experimental Section

## Dataset

The model dataset is a 50 × 50 pixel conductive-AFM dataset in which each pixel has current–voltage curve (128 voltage steps from 0 to 1.25 V). The response is the turn-on voltage, defined as the voltage at which the smoothed current first reaches a reference current of 20 pA or 10 pA, found by linear interpolation between neighboring voltage steps. A localized defect was introduced by adding a diode-like current to the curves within a disc of radius 6 pixels, which lowers the turn-on voltage there without changing the structural image.

## LLM-Reviewed Active Learning

*Active-learning loop:* each run starts from 20 randomly chosen pool pixels and then makes 100 further measurements. One model at a time acts as the driver and selects the next pixel as the unmeasured pixel. Before each new pixel is measured, both models predict its value, so that the absolute prediction error of each model is recorded for every measurement regardless of which model selected it. Measurements are grouped into blocks of 5 to 10. The first block is driven by DKL for 5 measurements; every later block is assigned by the LLM reviewer. Two reference policies, in which DKL or GPR drives all 100 measurements, use the same loop and produce the same records. Each policy is repeated with 20 random seeds, and a given seed uses the same initial pixels under every policy.

*LLM reviewer:* the LLM used in this work is gpt-oss:120b served locally through Ollama on ZGX Nano GB10 GPU. At the end of each block, it receives fixed instructions describing the two models and its task, together with a numerical evidence packet in JSON form; Notably, the LLM does not see experimental results, such as images and IV curves. The evidence packet contains the state of the run (measurements made, budget remaining, current driver, lowest response found and each model’s mean prediction error so far); a notebook of all earlier blocks with the driver, the LLM reviewer’s own hypothesis and expectation, and the outcome; the initial random measurements; the full error history; a regional summary over a 3 × 3 partition of the whole area, giving for each region the number of measured and unmeasured pixels, each model’s mean error, how often each model was the better predictor, the lowest value measured and the mean disagreement between the two models over unmeasured pixels; five unmeasured locations where the models disagree most; and three locations each model would select next, with its prediction, its uncertainty and the other model’s prediction. The reply is constrained by a JSON schema to four fields including the driver, the block length, a hypothesis explaining the choice, and an expectation of what the block should show if the hypothesis is right.

*Human Input:* human guidance is optional. When enabled, the evidence packet gains a section containing standing guidance supplied before the run, or notes added during the run, or the LLM reviewer’s earlier questions with their answers or an “unanswered” status. Notes and answers are written in plain text and collected at the next block boundary. The instructions then direct the LLM reviewer to treat human input as advice to follow it unless the evidence clearly contradicts it. LLM reviewer also states in its hypothesis whether it follows the human input or not, and why. Without human input, the instructions and the evidence packet are identical to those of a fully autonomous run.

# Supplementary Figures

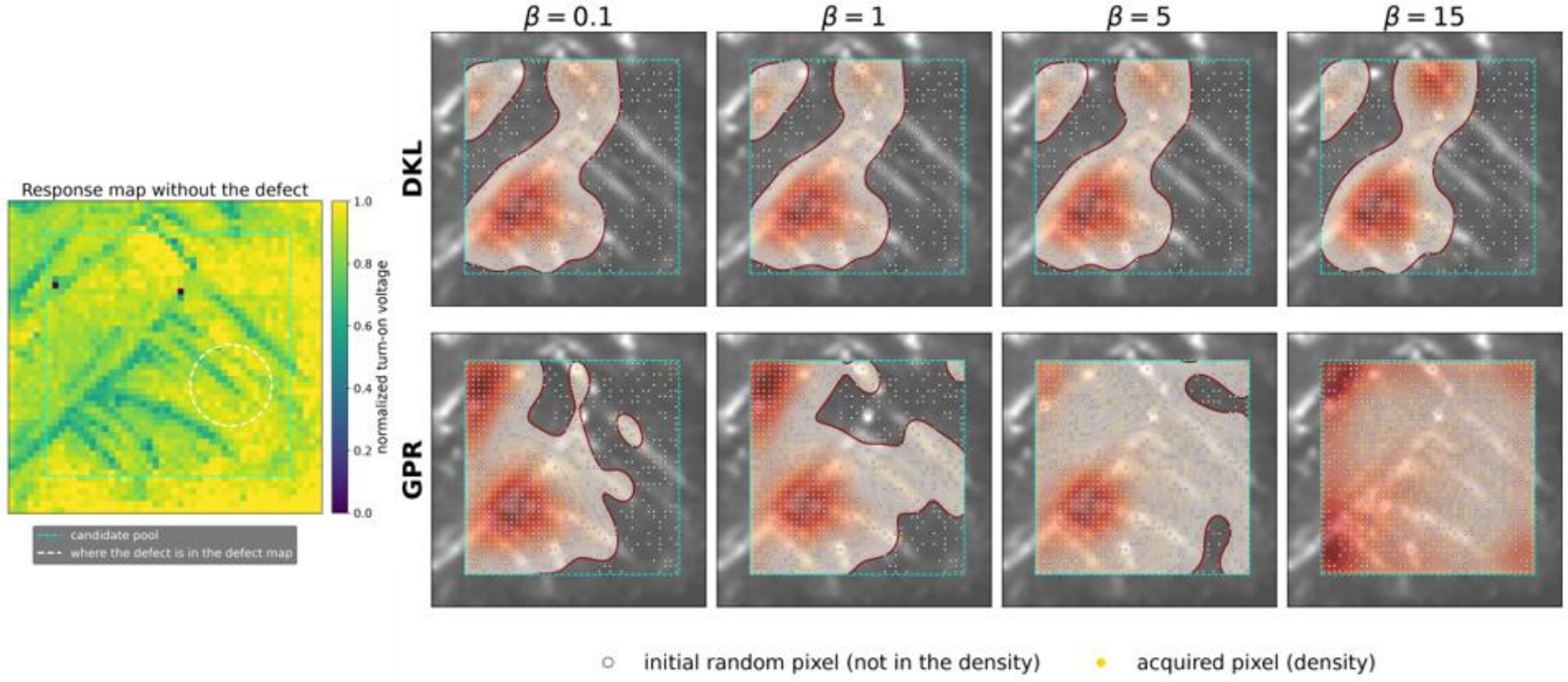

Figure S1. Sampling density map of structure-based DKL and coordinate-based GPR on the dataset without hidden defect, for acquisition $\beta$ values of 0.1, 1, 5, and 15.

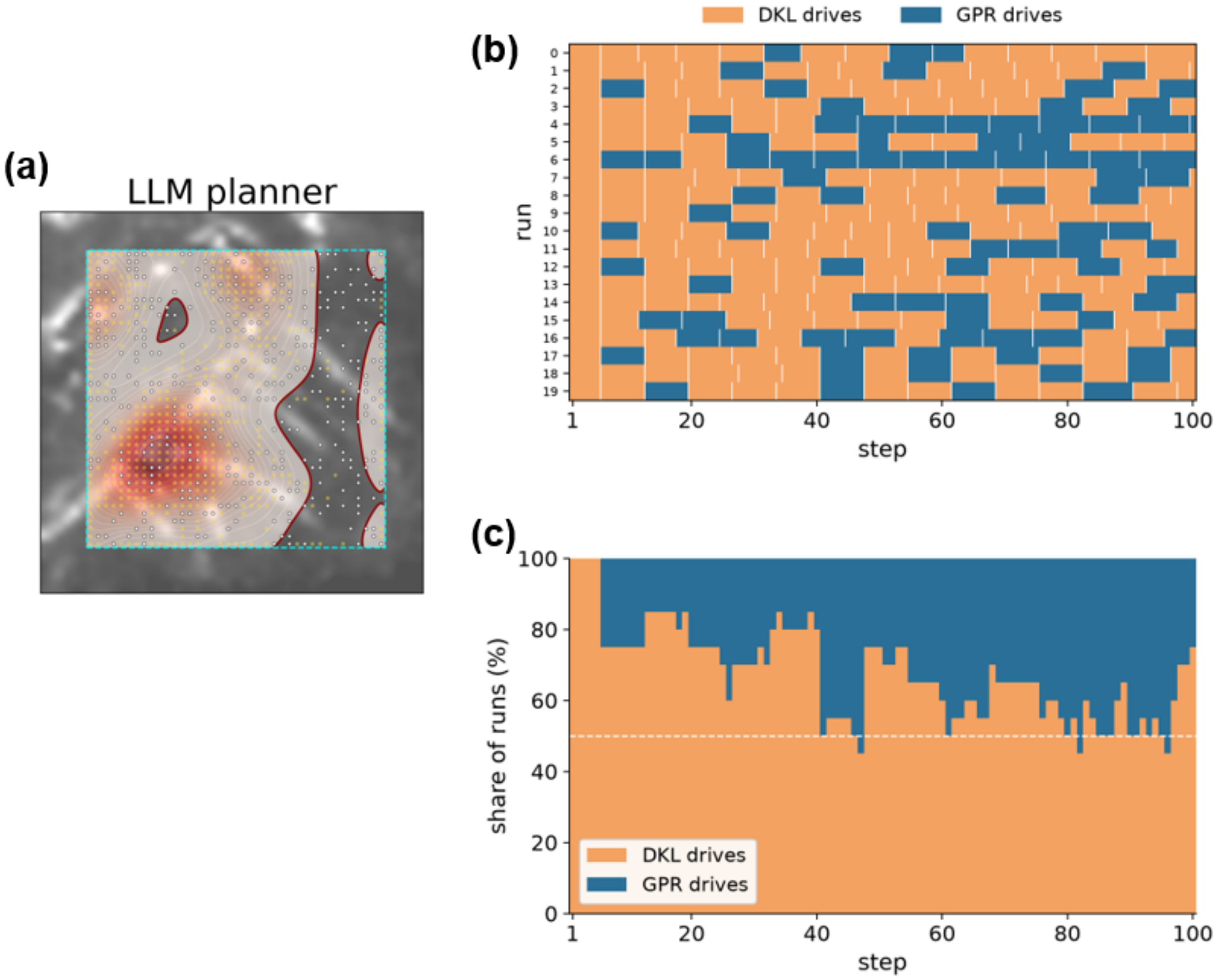

Figure S2. Behavior of the LLM reviewer over 20 runs on the defect-free dataset (a) Sampling density of the acquired pixels overlaid on the structural image; the black circle marks the injected hidden defect, and the initial random pixels are shown separately and not counted in the density. (b) Driver model selected by the reviewer at each step of each run. (c) Share of runs driven by each model at each step.